\documentclass{article}

\usepackage[T1]{fontenc}
\usepackage{microtype}
\usepackage{graphicx}
\usepackage{booktabs}
\usepackage{adjustbox}
\usepackage{subcaption}
\usepackage{amsmath}
\usepackage{amssymb}
\usepackage{xurl}
\usepackage{hyperref}

\usepackage[preprint]{icml2027}
\usepackage{placeins}
\usepackage{stfloats}
\usepackage{colortbl}
\usepackage{tabularx}

\definecolor{LabFixerRowBlue}{HTML}{E6F1FA}
\newsavebox{\LabFixerPipetteTable}
\newlength{\LabFixerResultsWidth}

\graphicspath{{figures/}}
\icmltitlerunning{LabFixer for Reliable Laboratory Manipulation}

\begin{document}

\twocolumn[
  \icmltitle{LabFixer: A Policy-Agnostic Execution Framework for Reliable Embodied Manipulation in
  Biomedical Laboratories}
  \icmlsetsymbol{corresponding}{*}
  \begin{icmlauthorlist}
    \icmlauthor{Zhaohui Du}{aff1,aff2}
    \icmlauthor{Huanbo Jin}{aff1,aff2}
    \icmlauthor{Jiaming Gu}{aff1,aff2}
    \icmlauthor{Quan Lu}{aff1,aff2}
    \icmlauthor{Xiwen Cao}{aff1,aff2}
    \icmlauthor{Qingwu Zeng}{aff1,aff2}
    \icmlauthor{Dongzhan Zhou}{aff3}
    \icmlauthor{Minting Pan}{aff3}
    \icmlauthor{Qi Wang}{aff4}
    \icmlauthor{Sixiang Liu}{aff1,aff2}
    \icmlauthor{Zhaoan Jia}{aff1,aff2}
    \icmlauthor{Hongmei Fei}{aff5}
    \icmlauthor{Ruru Liu}{aff6}
    \icmlauthor{Zhe Liu}{aff1,aff2,corresponding}
    \icmlauthor{Zhe Wang}{aff1,aff2,corresponding}
  \end{icmlauthorlist}
  \icmlaffiliation{aff1}{Key Laboratory of Smart Manufacturing in Energy Chemical Process Ministry
  of Education, East China University of Science and Technology, Shanghai, CN}
  \icmlaffiliation{aff2}{Department of Computer Science and Engineering, East China University of
  Science and Technology, Shanghai, CN}
  \icmlaffiliation{aff3}{Shanghai AI Laboratory, Shanghai, CN}
  \icmlaffiliation{aff4}{Department of Laboratory Medicine, Ruijin Hospital, Shanghai Jiao Tong
  University School of Medicine, Shanghai, CN}
  \icmlaffiliation{aff5}{School of Information Science and Technology, Shihezi University, Shihezi, CN}
  \icmlaffiliation{aff6}{School of Artificial Intelligence, Jilin University, Changchun, Jilin
  Province, CN}
  \icmlcorrespondingauthor{Zhe Wang}{wangzhe@ecust.edu.cn}
  \icmlcorrespondingauthor{Zhe Liu}{zhe.liu@ecust.edu.cn}
  \icmlkeywords{Laboratory Robotics, Embodied AI, Vision-Language Models, 3D Localization,
  Closed-loop Error Correction, Training-free}

  \vspace{0.10in}
  {\begin{minipage}{\textwidth}
    \centering
    \includegraphics[width=1\textwidth]{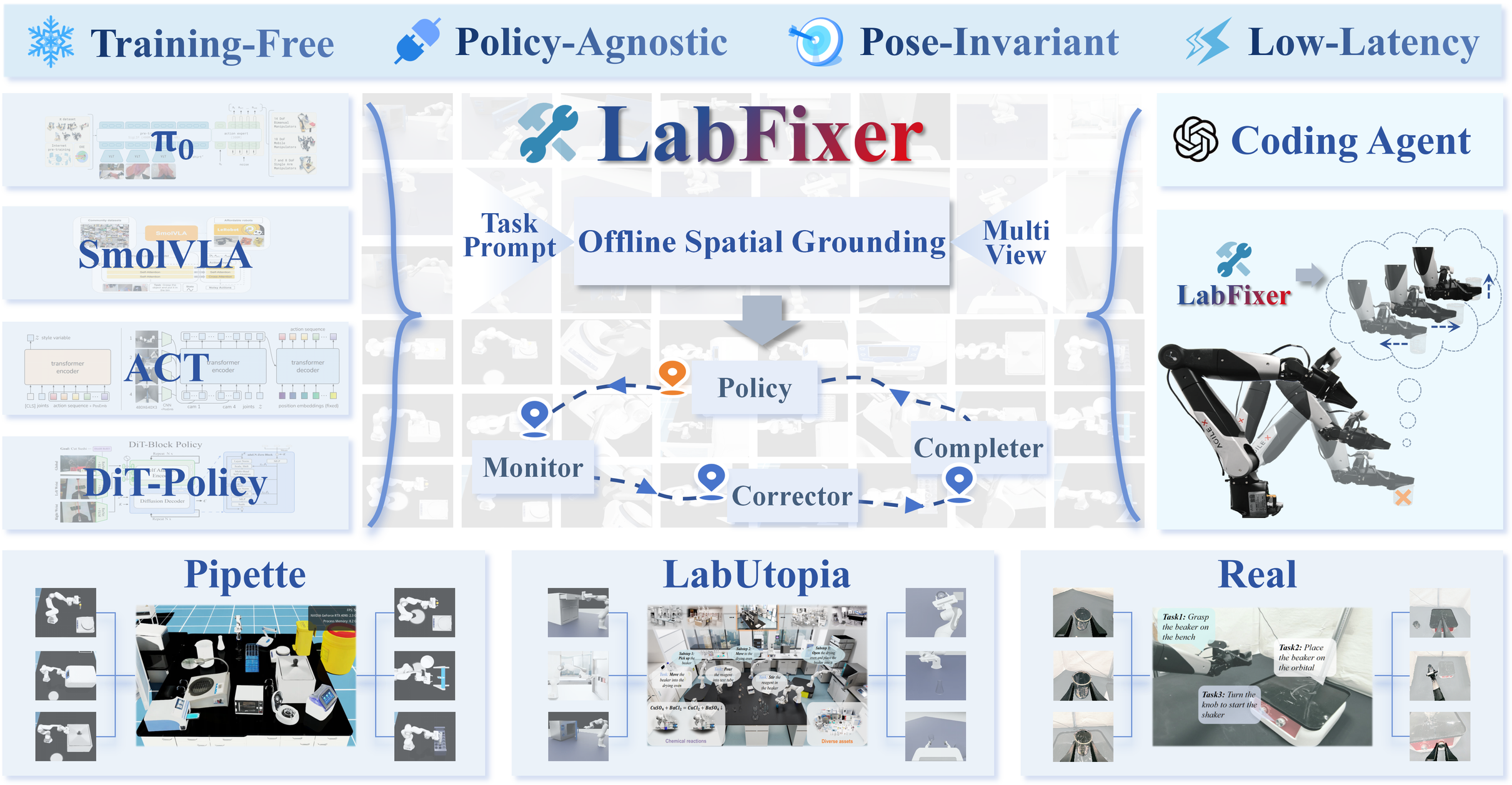}
    \captionsetup{hypcap=false}
    \captionof{figure}{LabFixer for closed-loop correction in laboratory manipulation. LabFixer is
    training-free and policy-agnostic, supports learned policies and coding agents, localizes
    targets across changes in object pose, and provides low-latency online correction. Offline,
    LabFixer uses task instructions and multiview observations to build and validate RGB-D locators
    for grasping, placement, and instrument operation. Online, the Monitor detects deviations at
    critical action boundaries, the Corrector adjusts the end effector based on its position
    relative to the target, and the Completer verifies recovery before returning control to the
    original policy. Experiments were conducted in the Pipette and LabUtopia simulators and on a
    physical robot.}
    \label{fig:teaser}
  \end{minipage}}
  \vspace{0.04in}
]
\printAffiliationsAndNotice{\textsuperscript{*}\,Corresponding authors.\par\noindent}

\begin{abstract}
Embodied AI aims to translate perception and task understanding into physical actions, yet
biomedical laboratories pose particular challenges: transparent containers, reflective surfaces, and
complex instruments complicate visual grounding and precise interaction. Consequently, even capable
manipulation policies may fail to achieve intended physical outcomes when small localization or
alignment errors cause missed grasps, misplaced objects, or unintended contact. To address this
challenge, we introduce LabFixer, a training-free, policy-agnostic execution framework that grounds,
monitors, and corrects physical actions generated by existing manipulation policies. Given task
instructions and scene observations, vision-language models identify manipulation targets and
construct verifiable RGB-D locators. A calibrated spatial offset then maps visual landmarks to
actual manipulation points. During execution, a Monitor detects deviations at task-critical action
boundaries. When necessary, a bounded Corrector temporarily takes control to realign the end
effector, while a Completer verifies the resulting physical state before handing control back to the
original policy. This design enables different manipulation policies to share a common execution
mechanism without fine-tuning the base policies or training additional recovery strategies. Across
17 tasks on two scientific laboratory simulation platforms, Pipette and LabUtopia, LabFixer improves
the average success rates of five manipulation policies by 29.43 and 15.11 percentage points,
respectively. The median computation times of its RGB-D locator and Corrector are 4.74 ms and 2.34
ms, respectively. These results demonstrate the value of an independent physical execution layer for
improving the reliability of embodied manipulation.
\ificmlshowauthors
  \space Code: \url{https://github.com/no-guess/LabFixer}.
\fi
\end{abstract}

\section{Introduction}
\label{sec:introduction}

Embodied AI has advanced through diverse approaches to robotic manipulation, evolving from
visuomotor policies such as ACT and Diffusion Policy \citep{zhao2023act,chi2025diffusion} to
foundation-model-based action generation. Vision-Language-Action (VLA) models integrate visual
perception, language understanding, and action generation into unified policies
\citep{kim2025openvla,black2025pi0}. In parallel, World Action Models (WAMs) incorporate
action-conditioned future prediction to connect world modeling with physical control
\citep{ye2026dreamzero,kim2026cosmos}. Recent studies have also explored general-purpose multimodal
models, such as GPT-6, as native robot policies that directly generate control targets without
robot-specific policy fine-tuning \citep{zhang2026robodojo,yang2026astranomy}. Despite these
different approaches to generating and organizing robot actions, a common challenge remains:
generated actions or executable programs do not guarantee successful physical interactions. Errors
in spatial localization, motion execution, and object contact can prevent robots from achieving
their intended outcomes, even when the underlying action generation process is reasonable.

Biomedical laboratories provide a particularly demanding environment for embodied manipulation.
Transparent vessels, reflective surfaces, and diverse instrument structures introduce substantial
visual and geometric complexity. Refraction and reflection can distort object boundaries and depth
measurements \citep{bai2026cleardepth,fan2026dfagrasp}, while visually identifiable landmarks may
not coincide with the actual grasping or contact points required for manipulation. Meanwhile,
laboratory workflows involve diverse interactions, from grasping and transferring containers to
operating instrument controls, each requiring different spatial references and contact conditions.
These characteristics make it challenging to establish reliable, task-specific geometric
relationships between the robot and its physical targets, particularly when visual observations
provide incomplete or misleading information.

Research on reliable robotic manipulation has explored several complementary directions. Action
optimization methods improve decision-making by evaluating candidate actions or refining action
sequences through feedback \citep{zhao2026tapsampling,li2026vlaattc,fu2026capx}. Execution
monitoring approaches detect deviations by assessing action consistency, task progress, or spatial
and temporal constraints \citep{agia2025sentinel,zhou2025codeasmonitor}. Failure recovery methods
further employ planning, learned recovery policies, or language-guided control to handle
unsuccessful interactions \citep{cornelio2024recover,dai2025racer}. However, these approaches
typically address action generation, failure detection, or recovery as separate problems. In
particular, detecting an execution deviation does not directly provide a physically grounded
correction, while existing recovery strategies may depend on task-specific designs or additional
training data. An important challenge therefore remains in enabling robots to independently relate
execution deviations to physical targets, perform appropriate corrective actions, and verify their
outcomes across different manipulation policies.

Addressing this challenge requires solving two interconnected problems. First, task instructions
must be translated into reliable three-dimensional manipulation targets
\citep{yuan2025robopoint,huang2025rekep}. Visual landmarks may not coincide with the actual grasping
or contact points, making semantic grounding, RGB-D localization, and spatial calibration essential
for accurate physical interaction. Second, corrective intervention must be coordinated with task
progress. The robot needs to identify critical action boundaries, determine whether geometric
correction is necessary, and verify the resulting physical state before resuming the original
policy.

To address these problems, we introduce LabFixer, a training-free, policy-agnostic framework for
reliable physical execution. LabFixer first constructs validated RGB-D locators from task
instructions and scene observations, establishing calibrated spatial relationships between visual
landmarks and manipulation targets. During execution, its Monitor detects deviations at
task-critical action boundaries, the Corrector performs bounded geometric adjustments, and the
Completer verifies physical outcomes before handing control back to the original policy. By
separating physical execution assurance from action generation, LabFixer enables different
manipulation policies to benefit from a shared mechanism for reliable physical interaction without
modifying or fine-tuning their underlying models.

The main contributions of this work are summarized as follows:
\begin{itemize}
  \item \textbf{Policy-agnostic physical execution.} We introduce LabFixer, a training-free
  framework that decouples physical execution assurance from action generation, enabling diverse
  manipulation policies to share a common mechanism for reliable physical interaction without policy
  fine-tuning or dedicated recovery-policy training.
  \item \textbf{Semantic-to-geometric target grounding.} We develop a VLM-driven approach that
  translates task instructions into validated RGB-D locators and calibrated three-dimensional
  manipulation targets, including those involving challenging transparent laboratory objects.
  \item \textbf{Task-aware closed-loop correction.} We devise a unified mechanism that coordinates
  deviation detection, bounded geometric correction, and physical outcome verification at
  task-critical action boundaries, enabling reliable intervention and control handoff during
  manipulation.
  \item \textbf{Systematic cross-policy and cross-platform evaluation.} We evaluate LabFixer across
  five manipulation policies and 17 tasks on two laboratory simulation platforms, demonstrating
  consistent improvements in manipulation success and analyzing localization accuracy, component
  contributions, and computational overhead.
\end{itemize}

\section{Related Works}
\label{sec:related-work}

\subsection{Autonomous Laboratories}

Autonomous laboratories use experimental results to guide subsequent experiments by linking
planning, execution, and measurement. The ANL system integrates modular instruments with automated
measurement and experiment selection \citep{fushimi2025autolab}, while RoboChem-Flex applies this
closed-loop workflow to reaction optimization \citep{pilon2026robochem}. RoboCulture combines vision
and force feedback for multistep plate handling \citep{angers2026roboculture}. LabUtopia and Pipette
provide simulation environments for laboratory manipulation, while LabVLA studies how written
protocols guide robot policies in simulated laboratories
\citep{li2025labutopia,liu2026pipette,ren2026labvla}. Reliable physical execution is essential to
these workflows because errors in transfers or instrument operation can affect both the current
measurement and the next experimental decision.

\subsection{Robot Learning for Manipulation}

Robot manipulation policies map observations and task instructions to actions for interactions such
as grasping, placement, and instrument operation. ACT predicts chunks of actions
\citep{zhao2023act}, while Diffusion Policy models action sequences as a conditional denoising
process \citep{chi2025diffusion}. DiT-Policy studies diffusion Transformer design
\citep{dasari2025dit}, and flow-based methods use flow matching or consistency flow training to
generate continuous actions \citep{zhang2024flow,yan2025maniflow}. Foundation-model approaches
extend the range of tasks that a policy can address. RT-2 transfers web-scale visual and language
knowledge to robot control \citep{zitkovich2023rt2}, Octo learns a generalist policy from diverse
robot trajectories \citep{ghosh2024octo}, and OpenVLA provides an open model conditioned on vision
and language \citep{kim2025openvla}. \(\pi_0\) uses a flow-matching action head for continuous
control, while SmolVLA emphasizes efficient training and deployment
\citep{black2025pi0,shukor2025smolvla}. These developments provide diverse action generators on top
of which LabFixer can monitor physical execution and correct deviations without retraining the base
policy.

\subsection{Execution Monitoring and Recovery}

Execution monitoring and recovery address deviations that emerge as a robot approaches, contacts, or
releases an object. Sentinel monitors temporal action consistency and task progress, while
Code-as-Monitor evaluates execution against generated constraints
\citep{agia2025sentinel,zhou2025codeasmonitor}. AHA provides language explanations of manipulation
failures, and FAIL-Detect estimates failure risk without training on failure examples
\citep{duan2025aha,xu2025faildetect}. For recovery, Recover plans corrective steps using symbolic
knowledge \citep{cornelio2024recover}, while RACER uses language-guided recovery demonstrations and
RecoveryChaining learns local recovery policies \citep{dai2025racer,vats2025recoverychaining}. FLARE
combines a runtime monitor with policies trained to retry or reset after failure
\citep{zhao2026flare}. LabFixer integrates detection, bounded geometric correction, and outcome
verification in a single execution loop that returns control to the original policy after
correction.

\section{LabFixer: Error Correction for Laboratory Manipulation}
\label{sec:method}

\subsection{Framework Overview}

\begin{figure*}[!t]
  \centering
  \includegraphics[width=1\textwidth]{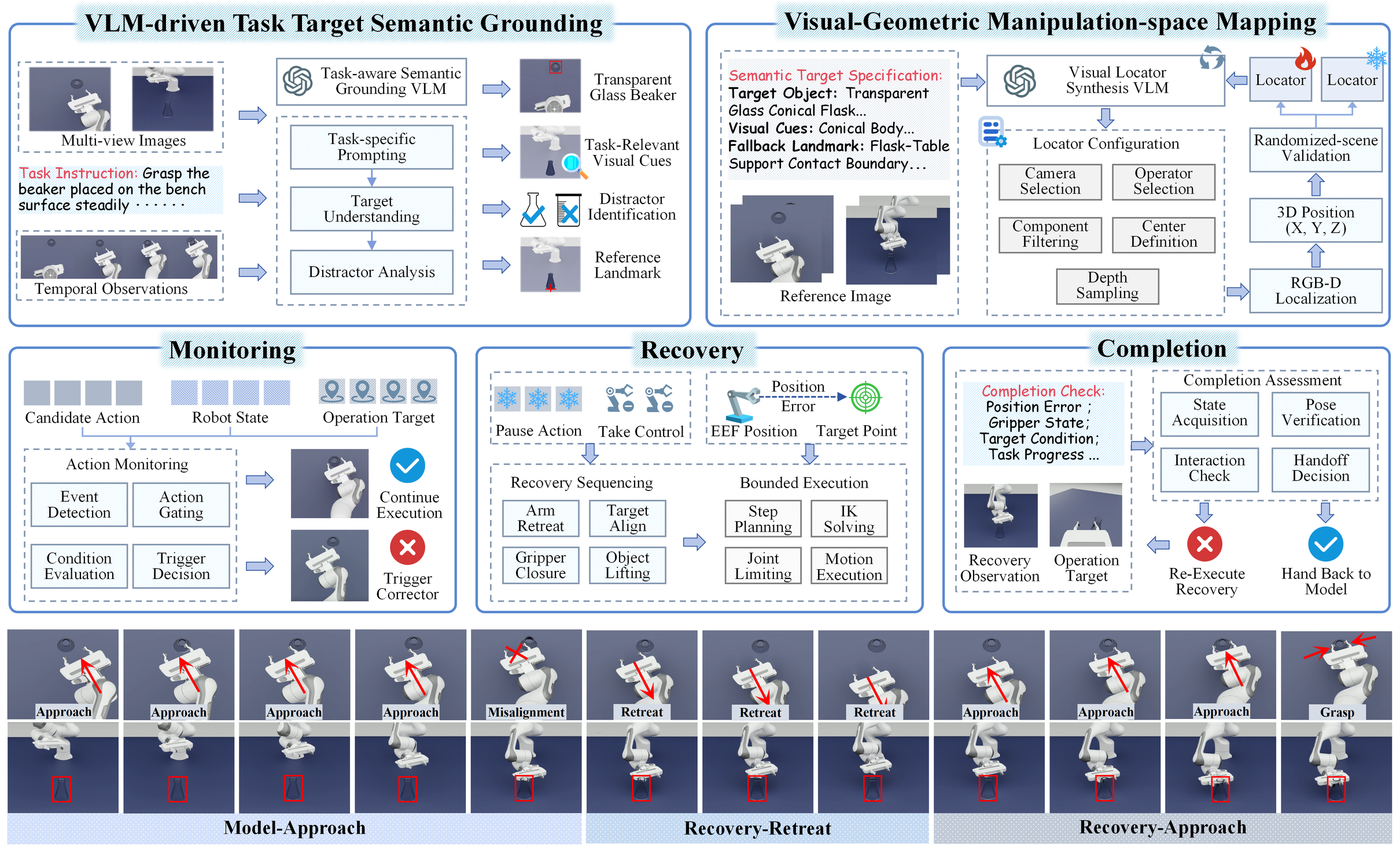}
  \caption{The LabFixer framework for closed-loop error correction in robotic laboratory tasks.
  During locator construction, a semantic grounding VLM identifies the operation target and relevant
  visual cues from the task instruction and visual observations. A locator synthesis VLM then
  constructs and validates a visual locator for three-dimensional target localization. During online
  recovery, the Monitor detects deviations at critical action boundaries, the Corrector takes
  control to perform recovery, and the Completer verifies the recovery outcome before handing
  control back to the policy. The bottom sequence illustrates recovery from grasp misalignment.}
  \label{fig:framework}
\end{figure*}

LabFixer is an execution monitoring and recovery framework for laboratory manipulation, which
assists robotic policies in completing tasks through visual localization and online error
correction. As illustrated in Figure~\ref{fig:framework}, the framework consists of two stages:
locator construction and online recovery. \textbf{During locator construction}, the semantic
grounding module parses task instructions and visual observations, based on which the
visual-geometric mapping module generates locators and obtains the robot manipulation target through
calibration. \textbf{During online execution}, the robotic policy generates task actions, and the
Monitor checks the deviation between the robot state and the manipulation target at critical action
boundaries. When error correction is required, the Corrector takes over control and executes
recovery actions; the Completer then determines whether the handover conditions are met based on the
post-recovery state, after which the original policy resumes task execution. Through the synergy of
locator construction and online recovery, LabFixer is able to correct manipulation deviations during
the execution of the original policy.

\FloatBarrier

\subsection{VLM-driven Task Target Semantic Grounding}

To construct visual locators capable of localizing manipulation targets, the semantic grounding
module identifies the actual objects that the robot interacts with from task instructions and visual
observations. Given a task instruction \(l\) and an image sequence \(\mathcal{I} = \left\{
I_{1},\ldots,I_{n} \right\}\) selected from normal training data, the Vision-Language Model (VLM)
generates a structured semantic description:

\begin{equation}
  \mathcal{S} = f_{\mathrm{sem}}(l,\mathcal{I},\tau),
  \label{eq:semantic}
\end{equation}

where \(\tau\) denotes the task type. The image sequence is selected in a fixed order from different
episodes, action stages, and camera views, containing at most three images. The semantic description
can be formulated as:

\begin{equation}
  \mathcal{A} = \operatorname{Fields}(\mathcal{S}) \subseteq \{o,c,d,b,r\},
  \label{eq:semantic-fields}
\end{equation}

where \(\operatorname{Fields}(\mathcal{S})\) denotes the attributes contained in the semantic
results; specifically, \(o\), \(c\), \(d\), \(b\) and \(r\) denote the manipulation target, visual
cues, distractors, backup landmarks, and their spatial relationships, respectively.

Laboratory manipulation targets differ in appearance and interaction modes. For grasping tasks, the
semantic grounding module identifies the container moving with the gripper based on the instruction
and action process, and extracts visual cues such as its shape. For instrument pressing tasks, the
module focuses on the control component that contacts the end-effector before the device state
changes, distinguishing it from the device panel and surrounding structures.

In addition to identifying the manipulation target, the module also describes objects or structures
that are easily confused with the target, and records available landmarks and their spatial
relationships with the target. The generated semantic description \(\mathcal{S}\) provides the
target and visual cues for constructing visual locators in the next stage.

\subsection{Visual-Geometric Manipulation-Space Mapping}

The semantic grounding module has identified the target that the robot needs to manipulate, but the
target description cannot be directly used for motion control. To obtain repeatable 3D positions,
the visual-geometric mapping module converts the semantic information into locator configurations,
and determines the actual manipulation target through scene validation and offset calibration. Given
a semantic description \(\mathcal{S}\) and a reference image \(I_{ref}\)\hspace{0pt}, the VLM
outputs a candidate configuration for the visual locator:

\begin{equation}
  \theta = f_{\mathrm{loc}}(\mathcal{S},I_{\mathrm{ref}}),
  \label{eq:locator}
\end{equation}

where \(\theta\) comprises the camera, visual operators, connected-component filtering rules, center
point definitions, and depth sampling parameters.

\begin{figure}[!htb]
  \centering
  \includegraphics[width=\columnwidth]{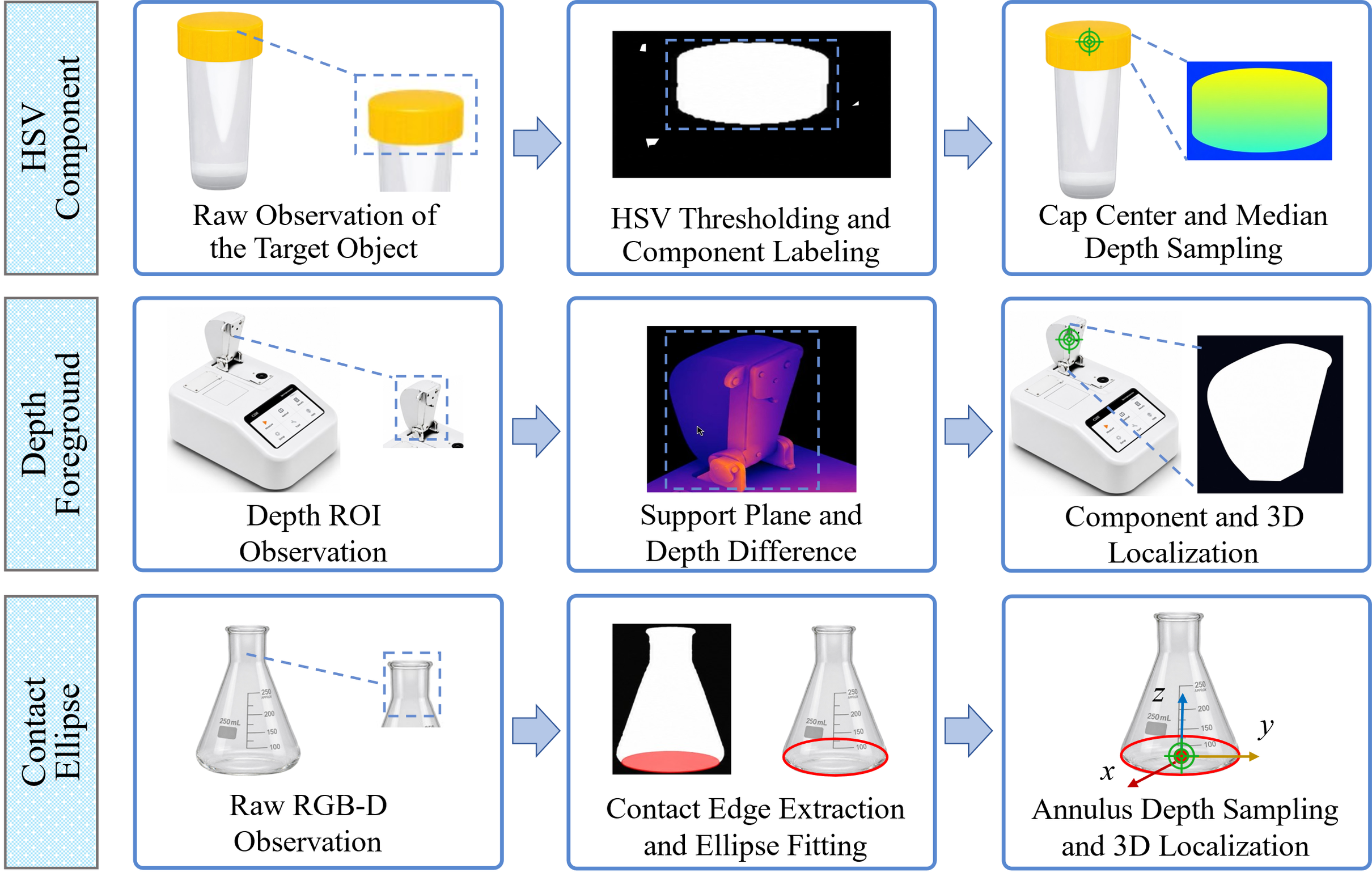}
  \caption{Visual localization operators.}
  \label{fig:operators}
\end{figure}

As shown in Figure~\ref{fig:operators}, the locator employs three types of visual operators based on
target characteristics. For targets such as test tube caps with significant color contrast against
the background, the target region is extracted via HSV segmentation, and the visual point is
determined using connected-component analysis. For components protruding from the instrument panel,
the foreground is extracted based on the depth difference between the target and the local
background, and the component position is then determined. For containers such as transparent
Erlenmeyer flasks with unstable surface depths, the visual point is determined by fitting the
contact boundary between the container and the supporting surface, and 3D localization is completed
using the depth of the surrounding supporting surface.

Given the pixel coordinates \((u,v)\) output by the locator and the corresponding depth along the
optical axis \(z\), the position of the visual point in the robot base coordinate frame is:

\begin{equation}
  p_L = R_{BC}\!\left(zK^{-1}\begin{bmatrix}u\\v\\1\end{bmatrix}\right)+t_{BC},
  \label{eq:backproject}
\end{equation}

where \(K\) is the camera intrinsic matrix; \(R_{BC}\) and \(t_{BC}\) denote the rotation and
translation from the camera frame to the robot base frame, respectively.

Each locator candidate is evaluated on randomized RGB-D validation scenes. The validator measures
the detection rate, mean 3D localization error, and maximum 3D localization error. A candidate is
frozen for downstream execution only if it meets the task-specific minimum detection rate and
both error limits. For a locator candidate \(\theta\), the validation condition is
\[
  \operatorname{Pass}(\theta)
  = \mathbf{1}\!\left[
    \begin{gathered}
      r_{\mathrm{det}}(\theta) \ge \tau_{\mathrm{det}} \;\land \\
      e_{\mathrm{mean}}(\theta) \le \tau_{\mathrm{mean}} \;\land \\
      e_{\mathrm{max}}(\theta) \le \tau_{\mathrm{max}}
    \end{gathered}
  \right],
\]
where \(r_{\mathrm{det}}\), \(e_{\mathrm{mean}}\), and \(e_{\mathrm{max}}\) denote the detection
rate, mean error, and maximum error, respectively, and the \(\tau\) terms are the task-specific
thresholds. The initial candidate can be retained immediately if it passes these checks.
Otherwise, the validator returns failure diagnostics to the VLM to guide the next parameter
update. If refinement fails to produce a candidate that passes validation for the direct target
within the allotted iterations, LabFixer selects a visual landmark with a fixed geometric
relationship to the target and repeats locator construction.

The visual localization point does not necessarily coincide with the actual manipulation point of
the robotic arm. Therefore, after the locator is frozen, the fixed offset between the two needs to
be calibrated. In the \(i\)-th calibration scene, let the visual localization point be \(p_{L}^{i}\)
and the end-effector position at the action boundary be \(p_{E}^{i}\)\hspace{0pt}; then the offset
in this scene is:

\begin{equation}
  \Delta^i = p_E^i - p_L^i,
  \label{eq:offset-per-scene}
\end{equation}

Taking the per-axis median of the offsets across multiple scenes yields the calibrated offset:

\begin{equation}
  \widehat{\Delta} = \operatorname{median}_i(\Delta^i),
  \label{eq:calibrated-offset}
\end{equation}

During online execution, the manipulation target is obtained from the current visual localization
point and the calibrated offset:

\begin{equation}
  p^\ast = p_L + \widehat{\Delta}.
  \label{eq:target}
\end{equation}

The manipulation target \(p^{\ast}\) serves as the positional reference for subsequent monitoring
and recovery.

\FloatBarrier

\subsection{Online Monitoring, Recovery, and Completion}

The manipulation target \(p^{\ast}\) obtained from visual-geometric mapping provides a positional
reference for online error correction. During task execution, LabFixer performs deviation detection,
recovery control, and state confirmation through the Monitor, Corrector, and Completer,
respectively. These three modules work collaboratively at critical manipulation stages and hand
control back to the original policy once recovery conditions are satisfied.

\begin{figure*}[!tbp]
  \centering
  \begin{minipage}[t]{0.47\textwidth}
    \centering
    \includegraphics[width=\linewidth,height=0.55\linewidth,keepaspectratio]{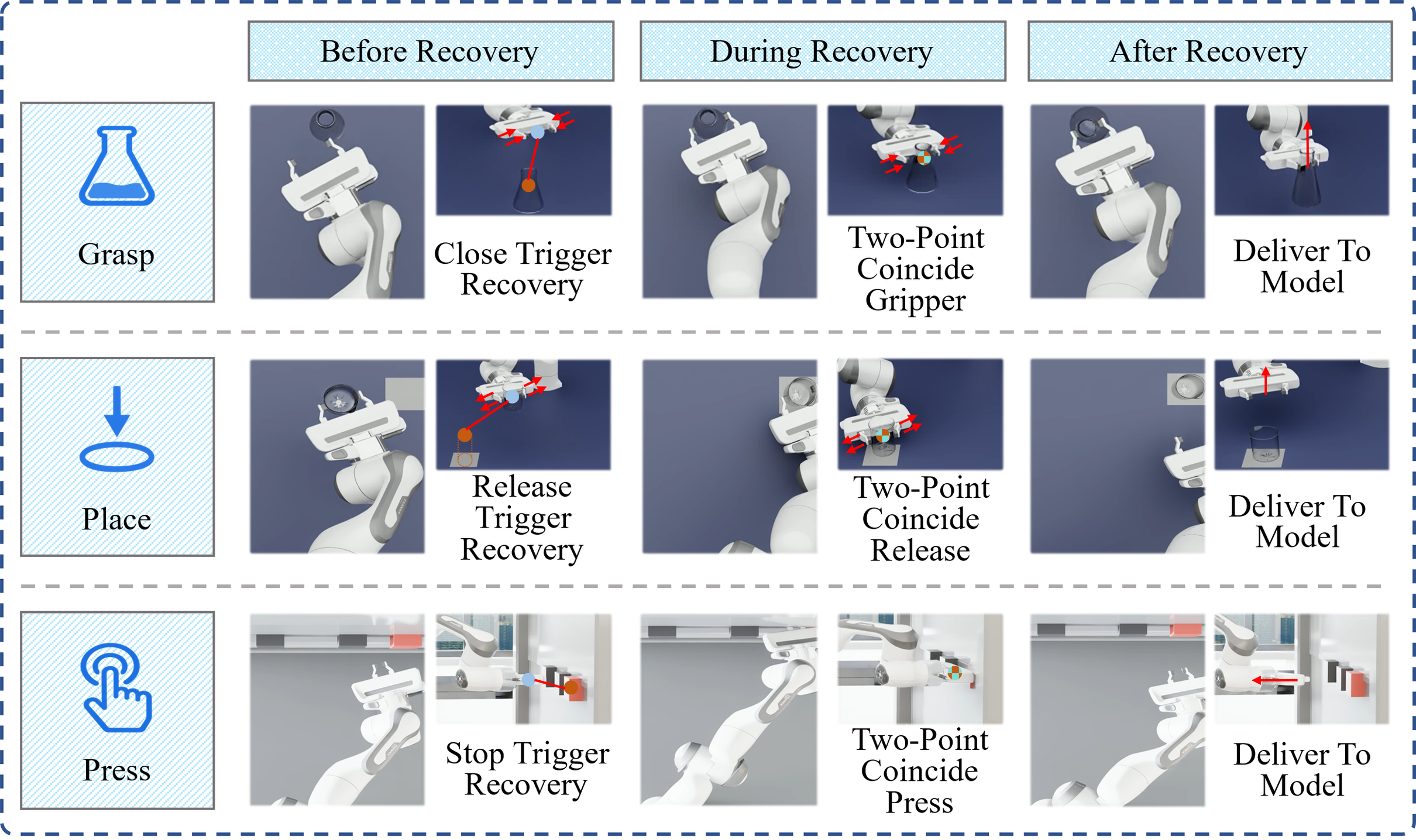}
    \caption{Recovery across manipulation tasks.}
    \label{fig:recovery}
  \end{minipage}\hfill
  \begin{minipage}[t]{0.47\textwidth}
    \centering
    \includegraphics[width=\linewidth,height=0.55\linewidth,keepaspectratio]{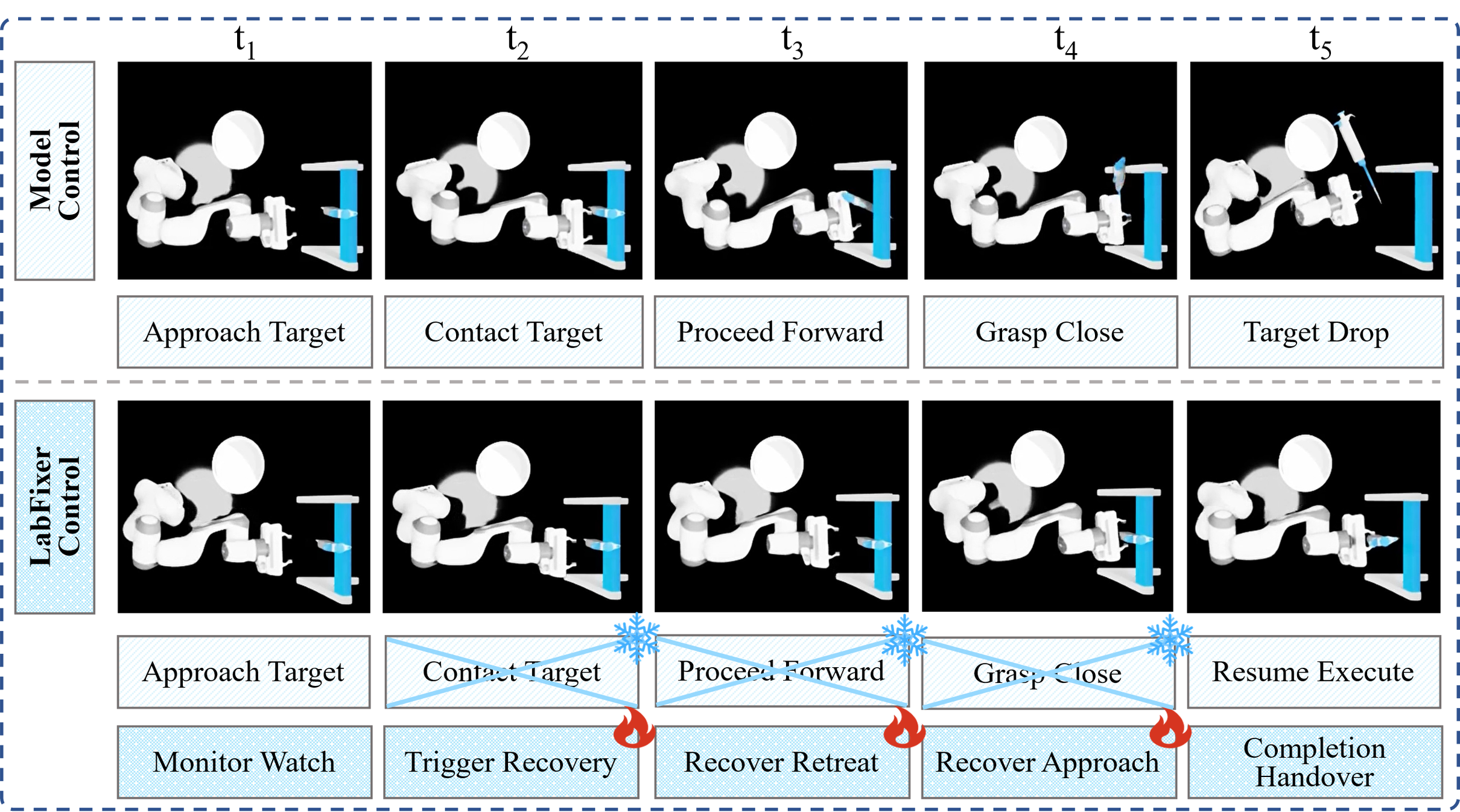}
    \caption{Comparison of policy execution with and without LabFixer.}
    \label{fig:comparison}
  \end{minipage}
\end{figure*}

\textbf{(1) Monitor:} The Monitor identifies critical manipulation stages according to the task type
and checks the current state before executing candidate actions. Let the end-effector position at
time \(t\) be \(p_{t}\) and the manipulation target be \(p^{\ast}\); the positional deviation is
given by:

\begin{equation}
  \boldsymbol{e}_t = p^\ast - p_t,\qquad e_t = \lVert\boldsymbol{e}_t\rVert_2.
  \label{eq:deviation}
\end{equation}

For action boundaries that require position checks, the error correction trigger condition can be
expressed as:

\begin{equation}
  m_t = g_\tau(a_t,s_t)\,\mathbf{1}[e_t > \epsilon_\tau],
  \label{eq:trigger}
\end{equation}

where \(a_{t}\) is the candidate action, \(s_{t}\) is the robot state, \(g_{\tau}\) denotes the
task-relevant action boundary condition, and \(\epsilon_{\tau}\) is the corresponding position
threshold. For grasping tasks, the deviation is checked before the gripper closes; for placing
tasks, the check is performed before the release action; and for pressing tasks, whether recovery is
required is determined by combining the end-effector position and the stagnation state. As shown in
Figure~\ref{fig:recovery}, the detection timing for different tasks corresponds to their critical
interaction actions.

\textbf{(2)Corrector:} Once the Monitor triggers error correction, the Corrector pauses the original
policy actions and generates recovery actions based on the manipulation target. Let the Cartesian
displacement generated by the recovery controller under the current state be \(\Delta p_{t}\); then
it satisfies:

\begin{equation}
  \lVert\Delta p_t\rVert_2 \le \delta_{\max},\qquad p_t^{\mathrm{cmd}} = p_t+\Delta p_t,
  \label{eq:bounded-control}
\end{equation}

where \(\delta_{\max}\) is the configured maximum single-step displacement, and \(p_{t}^{cmd}\) is
the position target for the current cycle. The recovery controller further computes the joint
targets via inverse kinematics:

\begin{equation}
  q_t^{\mathrm{cmd}} = \operatorname{IK}(p_t^{\mathrm{cmd}},R_t),
  \label{eq:ik}
\end{equation}

where \(R_{t}\) denotes the current end-effector orientation; the joint targets are simultaneously
constrained by the single-step change and the look-ahead margin. For grasping tasks, the system can
sequentially execute opening the gripper, retreating, aligning, and closing; for placing tasks, it
maintains the grasp during alignment and releases the object once the release condition is
satisfied; and for pressing tasks, it adjusts the end-effector based on the target position.
Figure~\ref{fig:comparison} compares the execution process of the original policy and that with
LabFixer, where LabFixer performs recovery by retreating and re-approaching the target after
detecting a deviation.

\textbf{(3) Completer:} After the Corrector executes recovery actions, the Completer checks the
recovery state based on new observations. Taking continuous position confirmation as an example, its
geometric condition can be expressed as:

\begin{equation}
  C_{\mathrm{pos}}(t) = \prod_{k=0}^{H-1}\mathbf{1}[e_{t-k} \le \epsilon_c],
  \label{eq:completion-check}
\end{equation}

where \(\epsilon_{c}\) is the completion tolerance, and \(H\) is the number of control cycles
required for continuous confirmation. The Completer also checks physical conditions such as the
gripper state, gripper closure, or pull-back based on the task, and determines the control
assignment accordingly:

\begin{equation}
  u_{t+1} = \begin{cases}\text{Policy},& C_\tau(t)=1,\\\text{Corrector},& C_\tau(t)=0.\end{cases}
  \label{eq:handoff}
\end{equation}

where \(C_{\tau}(t)\) denotes the task-specific completion confirmation condition. Once this
condition is met, the system hands control back to the original policy; otherwise, it continues the
recovery process.

\FloatBarrier

\section{Experimental Results and Analysis}
\label{sec:experiments}

To evaluate the performance of LabFixer, we compare the task success rates of different policies
with and without LabFixer on the Pipette \citep{liu2026pipette} and LabUtopia
\citep{li2025labutopia} platforms. Regarding the semantic parsing and localization components, we
evaluate the task semantic parsing capability of the Vision-Language Model (VLM), the locator
generation and validation results, and the 3D localization accuracy in frozen scenes. The impact of
the Monitor, Corrector, and Completer on task success rates is analyzed through paired-episode
ablation experiments, and the computation time of each module is measured to assess the
computational overhead introduced by LabFixer.

\subsection{Cross-Policy and Cross-Task Evaluation}

\begin{table*}[!tbp]
  \centering
  \caption{Task Success Rates of Different Policies With and Without LabFixer on Pipette.}
  \label{tab:pipette}
  \footnotesize
  \setlength{\tabcolsep}{\dimexpr 20pt/11\relax}
  \begin{lrbox}{\LabFixerPipetteTable}
  \begin{tabular}{lcccccccccc}
    \toprule
    \textbf{Model} & \shortstack{\textbf{Pick Up the}\\\textbf{Tube}} & \shortstack{\textbf{Pick Up the}\\\textbf{Pipette}} & \shortstack{\textbf{Open the}\\\textbf{Centrifuge}\\\textbf{Lid}} & \shortstack{\textbf{Take Out}\\\textbf{the Petri}\\\textbf{Dish}} & \shortstack{\textbf{Place the}\\\textbf{Petri Dish}} & \shortstack{\textbf{Place the}\\\textbf{Pipette on}\\\textbf{the Pipette}\\\textbf{Stand}} & \shortstack{\textbf{Take the}\\\textbf{Centrifuge}\\\textbf{Tube from}\\\textbf{the Balance}} & \shortstack{\textbf{Place the}\\\textbf{Centrifuge}\\\textbf{Tube on the}\\\textbf{Balance}} & \shortstack{\textbf{Open the}\\\textbf{Water Bath}\\\textbf{Lid}} & \shortstack{\textbf{Close the}\\\textbf{Spectrophotometer}} \\
    \midrule
    DiT-DDPM & 21.67\(\pm\)1.20 & 36.67\(\pm\)3.84 & 86.33\(\pm\)0.67 & 56.00\(\pm\)4.51 & 65.67\(\pm\)1.20 & 50.33\(\pm\)4.26 & 39.33\(\pm\)2.91 & 19.33\(\pm\)2.33 & 39.67\(\pm\)2.03 & 88.67\(\pm\)2.33 \\
    \rowcolor{LabFixerRowBlue}
    \textbf{+LabFixer} & \textbf{63.33\(\pm\)1.45} & \textbf{63.33\(\pm\)2.73} & \textbf{91.33\(\pm\)0.88} & \textbf{86.67\(\pm\)1.45} & \textbf{84.00\(\pm\)2.89} & \textbf{79.00\(\pm\)2.08} & \textbf{69.67\(\pm\)2.40} & \textbf{42.33\(\pm\)2.85} & \textbf{66.33\(\pm\)2.33} & \textbf{95.67\(\pm\)0.88} \\
    \addlinespace[1.5pt]
    DiT-FM & 24.67\(\pm\)2.33 & 38.00\(\pm\)1.73 & 91.00\(\pm\)2.08 & 1.00\(\pm\)0.58 & 35.00\(\pm\)0.58 & 59.00\(\pm\)5.29 & 41.00\(\pm\)4.58 & 7.33\(\pm\)0.67 & 45.67\(\pm\)3.38 & 81.67\(\pm\)1.20 \\
    \rowcolor{LabFixerRowBlue}
    \textbf{+LabFixer} & \textbf{44.33\(\pm\)2.73} & \textbf{62.33\(\pm\)1.76} & \textbf{99.67\(\pm\)0.33} & \textbf{1.00\(\pm\)0.58} & \textbf{51.00\(\pm\)1.15} & \textbf{64.33\(\pm\)1.76} & \textbf{62.33\(\pm\)1.33} & \textbf{12.33\(\pm\)0.88} & \textbf{49.67\(\pm\)3.53} & \textbf{87.67\(\pm\)1.45} \\
    \addlinespace[1.5pt]
    ACT & 13.00\(\pm\)4.36 & 40.00\(\pm\)2.00 & 51.67\(\pm\)2.33 & 30.00\(\pm\)3.51 & 41.67\(\pm\)3.18 & 26.33\(\pm\)4.33 & 8.33\(\pm\)1.20 & 2.00\(\pm\)1.53 & 25.67\(\pm\)4.06 & 91.33\(\pm\)0.88 \\
    \rowcolor{LabFixerRowBlue}
    \textbf{+LabFixer} & \textbf{59.00\(\pm\)5.86} & \textbf{61.67\(\pm\)4.33} & \textbf{92.67\(\pm\)2.19} & \textbf{72.33\(\pm\)5.36} & \textbf{81.33\(\pm\)1.76} & \textbf{56.67\(\pm\)6.49} & \textbf{74.00\(\pm\)2.52} & \textbf{4.00\(\pm\)2.65} & \textbf{41.00\(\pm\)7.02} & \textbf{92.00\(\pm\)2.00} \\
    \addlinespace[1.5pt]
    pi0 & 5.00\(\pm\)0.00 & 10.00\(\pm\)2.08 & 7.67\(\pm\)1.45 & 4.00\(\pm\)1.00 & 22.00\(\pm\)4.36 & 8.00\(\pm\)1.00 & 1.33\(\pm\)0.33 & 0.67\(\pm\)0.33 & 4.67\(\pm\)0.88 & 50.33\(\pm\)1.45 \\
    \rowcolor{LabFixerRowBlue}
    \textbf{+LabFixer} & \textbf{53.67\(\pm\)4.81} & \textbf{51.33\(\pm\)0.67} & \textbf{85.67\(\pm\)0.88} & \textbf{82.00\(\pm\)1.53} & \textbf{64.67\(\pm\)5.67} & \textbf{46.33\(\pm\)4.06} & \textbf{47.00\(\pm\)4.04} & \textbf{19.00\(\pm\)0.58} & \textbf{49.00\(\pm\)2.52} & \textbf{74.00\(\pm\)5.13} \\
    \addlinespace[1.5pt]
    Smolvla & 24.00\(\pm\)3.06 & 35.00\(\pm\)1.15 & 58.33\(\pm\)3.71 & 26.33\(\pm\)0.67 & 50.33\(\pm\)1.20 & 48.67\(\pm\)3.71 & 23.33\(\pm\)2.73 & 13.33\(\pm\)2.19 & 27.00\(\pm\)2.65 & 66.00\(\pm\)4.04 \\
    \rowcolor{LabFixerRowBlue}
    \textbf{+LabFixer} & \textbf{72.00\(\pm\)9.50} & \textbf{66.33\(\pm\)2.85} & \textbf{96.00\(\pm\)2.52} & \textbf{91.00\(\pm\)0.58} & \textbf{93.33\(\pm\)0.67} & \textbf{57.00\(\pm\)6.66} & \textbf{75.67\(\pm\)4.18} & \textbf{52.67\(\pm\)4.41} & \textbf{45.33\(\pm\)2.33} & \textbf{82.33\(\pm\)6.33} \\
    \bottomrule
  \end{tabular}
  \end{lrbox}
  \global\LabFixerResultsWidth=\wd\LabFixerPipetteTable
  \resizebox{\linewidth}{!}{\usebox{\LabFixerPipetteTable}}
\end{table*}

\begin{table*}[!t]
  \centering
  \caption{Task Success Rates of Different Policies With and Without LabFixer on LabUtopia.}
  \label{tab:labutopia}
  \footnotesize
  \setlength{\tabcolsep}{4.0pt}
  \begin{adjustbox}{width=\linewidth}
  \begin{tabularx}{\LabFixerResultsWidth}{l*{7}{>{\centering\arraybackslash}X}}
    \toprule
    \textbf{Model} & \textbf{Close Door} & \textbf{Close Drawer} & \textbf{Open Door} & \textbf{Pick} & \textbf{Place} & \textbf{Pour} & \textbf{Press} \\
    \midrule
    DiT-DDPM & 99.33\(\pm\)0.67 & 99.00\(\pm\)1.00 & 41.33\(\pm\)2.85 & 0.33\(\pm\)0.33 & 23.00\(\pm\)3.21 & 0.00\(\pm\)0.00 & 78.67\(\pm\)2.60 \\
    \rowcolor{LabFixerRowBlue}
    \textbf{+LabFixer} & \textbf{100.00\(\pm\)0.00} & \textbf{100.00\(\pm\)0.00} & \textbf{58.00\(\pm\)2.52} & \textbf{37.00\(\pm\)2.65} & \textbf{68.33\(\pm\)2.33} & 0.00\(\pm\)0.00 & \textbf{89.33\(\pm\)1.20} \\
    \addlinespace[1.5pt]
    DiT-FM & 98.67\(\pm\)0.33 & 99.67\(\pm\)0.33 & 23.00\(\pm\)2.65 & 0.00\(\pm\)0.00 & 37.33\(\pm\)0.33 & 1.33\(\pm\)0.88 & 80.67\(\pm\)2.60 \\
    \rowcolor{LabFixerRowBlue}
    \textbf{+LabFixer} & \textbf{100.00\(\pm\)0.00} & \textbf{100.00\(\pm\)0.00} & \textbf{28.67\(\pm\)1.45} & \textbf{35.67\(\pm\)1.20} & \textbf{62.67\(\pm\)2.60} & \textbf{3.33\(\pm\)0.33} & \textbf{92.67\(\pm\)1.20} \\
    \addlinespace[1.5pt]
    ACT & 99.00\(\pm\)0.58 & 99.33\(\pm\)0.67 & 63.00\(\pm\)2.08 & 0.00\(\pm\)0.00 & 95.33\(\pm\)0.88 & 50.00\(\pm\)3.61 & 96.33\(\pm\)1.86 \\
    \rowcolor{LabFixerRowBlue}
    \textbf{+LabFixer} & \textbf{99.67\(\pm\)0.33} & \textbf{100.00\(\pm\)0.00} & \textbf{65.33\(\pm\)1.76} & \textbf{82.67\(\pm\)1.86} & \textbf{96.33\(\pm\)0.67} & \textbf{52.67\(\pm\)1.86} & \textbf{96.33\(\pm\)1.45} \\
    \addlinespace[1.5pt]
    pi0 & 99.67\(\pm\)0.33 & 99.67\(\pm\)0.33 & 0.33\(\pm\)0.33 & 0.67\(\pm\)0.33 & 16.33\(\pm\)1.45 & 0.00\(\pm\)0.00 & 38.33\(\pm\)1.20 \\
    \rowcolor{LabFixerRowBlue}
    \textbf{+LabFixer} & \textbf{100.00\(\pm\)0.00} & \textbf{100.00\(\pm\)0.00} & \textbf{6.33\(\pm\)0.67} & \textbf{38.33\(\pm\)1.20} & \textbf{49.33\(\pm\)1.45} & \textbf{0.33\(\pm\)0.33} & \textbf{91.00\(\pm\)1.00} \\
    \addlinespace[1.5pt]
    Smolvla & 99.67\(\pm\)0.33 & 100.00\(\pm\)0.00 & 4.33\(\pm\)0.33 & 0.00\(\pm\)0.00 & 47.67\(\pm\)1.45 & 0.00\(\pm\)0.00 & 34.33\(\pm\)0.88 \\
    \rowcolor{LabFixerRowBlue}
    \textbf{+LabFixer} & \textbf{100.00\(\pm\)0.00} & \textbf{100.00\(\pm\)0.00} & \textbf{13.67\(\pm\)0.67} & \textbf{55.33\(\pm\)3.76} & \textbf{49.00\(\pm\)2.65} & 0.00\(\pm\)0.00 & \textbf{83.33\(\pm\)1.20} \\
    \bottomrule
  \end{tabularx}
  \end{adjustbox}
\end{table*}

To evaluate the generalization capability of LabFixer across different manipulation policies, tasks,
and scene variations, we compare the task success rates of five policies (DiT-DDPM, DiT-FM, ACT,
\(\pi_0\), and SmolVLA) with and without LabFixer on two scientific laboratory simulation platforms,
Pipette and LabUtopia. The Pipette platform contains 10 tasks, involving the picking and placing of
pipettes and centrifuge tubes, Petri dish manipulation, and laboratory equipment operation. The
LabUtopia platform contains 7 tasks, including opening and closing doors, closing drawers, picking,
placing, pouring, and pressing. Each policy is evaluated in 3 groups per task, with 100 episodes per
group, and we report the mean and standard error of the mean (SEM) of the success rates across the 3
groups. To verify generalization, the Pipette platform uses 3 different random seeds for domain
randomization, while the LabUtopia platform randomly generates target positions for each evaluation.

As shown in Table~\ref{tab:pipette}, on the Pipette platform, LabFixer improves the success rates of
five policies on most tasks, and brings substantial improvements to tasks where the baselines have
relatively low success rates. For example, the success rate of ACT on the "taking the centrifuge
tube from the balance" task increases from 8.33\% to 74.00\%, and that of \(\pi_0\) on the "taking
out the Petri dish" task increases from 4.00\% to 82.00\%. The success rates of SmolVLA on these two
tasks also increase from 23.33\% and 26.33\% to 75.67\% and 91.00\%, respectively. These results
indicate that the benefits of LabFixer span different policies and object manipulation tasks. In
contrast, the post-improvement success rates of all policies on the "placing the centrifuge tube on
the balance" task remain lower than those on most of their other tasks, indicating that tasks within
the same object manipulation category also exhibit varying error correction effects. The success
rate of DiT-FM on the "taking out the Petri dish" task remains 1.00\% both with and without
LabFixer, further reflecting that the method\textquotesingle s benefits depend on both the base
policy and the task.

As shown in Table~\ref{tab:labutopia}, on the LabUtopia platform, LabFixer yields notable
improvements on tasks such as Pick, Place, and Press. The success rate of ACT on the Pick task
increases from 0.00\% to 82.67\%; \(\pi_0\) on the Press task increases from 38.33\% to 91.00\%; and
DiT-DDPM on the Place task increases from 23.00\% to 68.33\%. These results indicate that LabFixer
can improve the success rates of different policies in picking, placing, and pressing tasks. For
Close Door and Close Drawer, the baseline success rates of all policies are already close to 100\%,
and they remain at a high level with LabFixer. On the Pour task, the success rate of ACT with
LabFixer increases from 50.00\% to 52.67\%, while the success rates of DiT-DDPM and SmolVLA both
remain at 0.00\%. Overall, LabFixer achieves substantial gains on tasks where baselines have low
success rates, while preserving the original performance on tasks where baselines already perform
well.

\FloatBarrier

\subsection{VLM Semantic Understanding Evaluation}

\begin{figure*}[!t]
  \centering
  \includegraphics[width=0.99\textwidth]{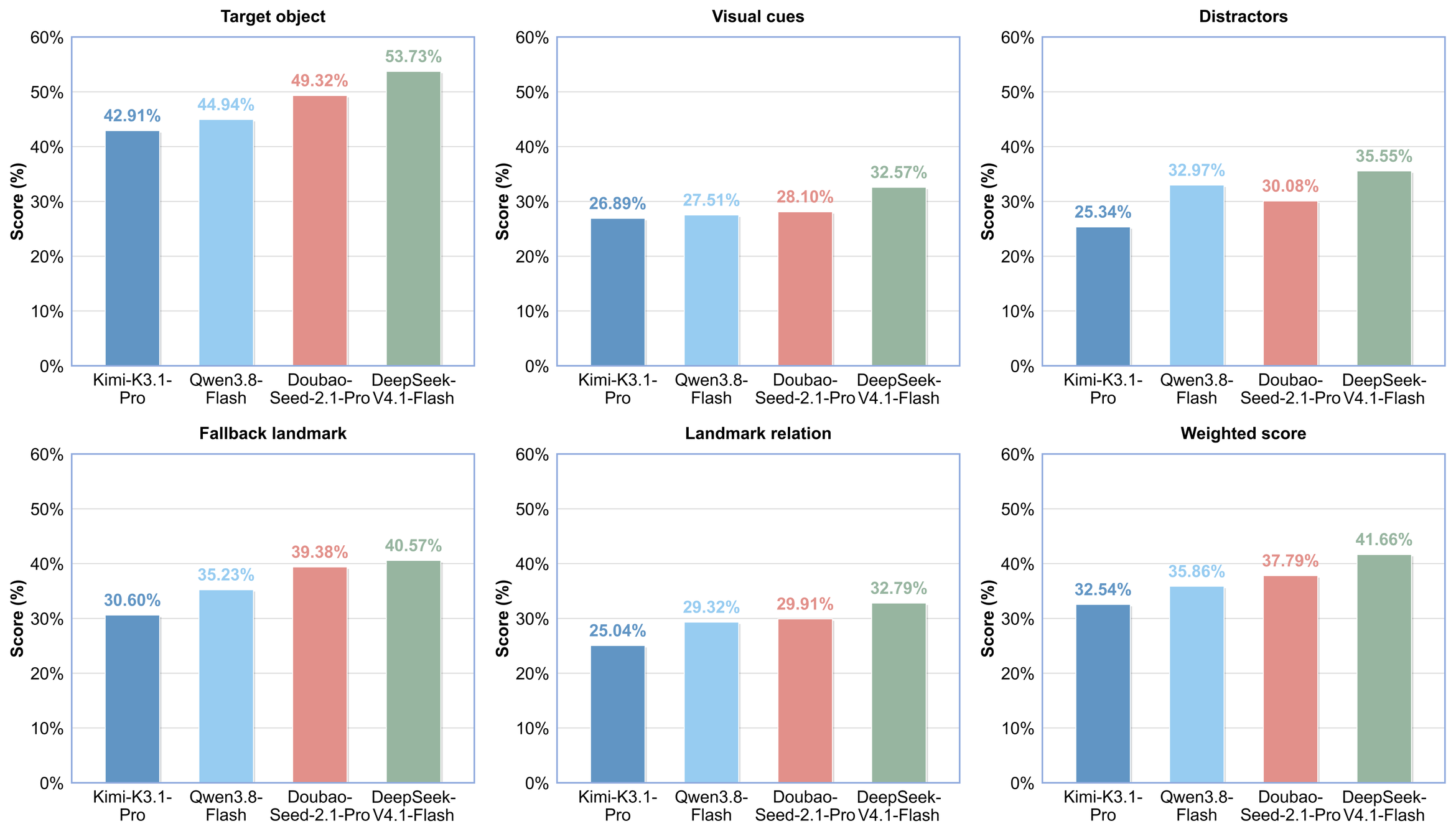}
  \caption{Semantic understanding performance across VLMs.}
  \label{fig:semantics}
\end{figure*}

To evaluate the semantic parsing capability of Vision-Language Models (VLMs) for laboratory tasks,
this experiment compares Kimi-K3.1-Pro, Qwen3.8-Flash, Doubao-Seed-2.1-Pro, and DeepSeek-V4.1-Flash.
The evaluation covers five fields: target object, visual cues, distractors, backup landmarks, and
spatial relationships, and computes a weighted score. The results of each model are shown in
Figure~\ref{fig:semantics}.

DeepSeek-V4.1-Flash achieves the highest score on all five field metrics, with a weighted score of
41.66\%, outperforming Kimi-K3.1-Pro by 9.12 percentage points, Qwen3.8-Flash by 5.80, and
Doubao-Seed-2.1-Pro by 3.87. This advantage spans different types of task information, including
target objects, visual attributes, and spatial references, providing support for LabFixer to extract
structured localization information from natural language instructions. Specifically,
DeepSeek-V4.1-Flash reaches 53.73\% on the target object field, 40.57\% on the backup landmark
field, and 32.79\% on the landmark relationship field. This demonstrates that the VLM can extract
not only the direct manipulation object but also target-related reference information, providing a
semantic basis for subsequent locator generation.

\subsection{VLM-Based Locator Generation and Verification}

To evaluate the capability of Vision-Language Models (VLMs) in generating locators based on task
configurations, we employ four models to generate locators under six configurations and validate the
generated results. The evaluation metrics include the final operator match rate, strict convergence
rate, average number of iterations, and initial localization error. Each configuration is
evaluated on 50 randomized validation scenes. Strict convergence requires a locator candidate to
meet the detection-rate and error criteria in Section~3.3. The results are shown in
Table~\ref{tab:locators}.

\begin{table}[H]
  \centering
  \caption{Locator Generation and Iterative Verification Results.}
  \label{tab:locators}
  \footnotesize
  \setlength{\tabcolsep}{2.5pt}
  \begin{adjustbox}{max width=\linewidth}
  \begin{tabular}{@{}lcccc@{}}
    \toprule
    \textbf{Model} & \shortstack{\textbf{Final}\\\textbf{operator}\\\textbf{match}} & \shortstack{\textbf{Strict}\\\textbf{convergence}} & \shortstack{\textbf{Mean}\\\textbf{iterations}} & \shortstack{\textbf{Initial}\\\textbf{error (mm)}} \\
    \midrule
    Kimi-K3.1-Pro & 83.33\% & 33.33\% & \textbf{3.67} & 34.38 \\
    Qwen3.8-Flash & \textbf{100.00\%} & 16.67\% & 14.00 & 37.95 \\
    DeepSeek-V4.1-Flash & \textbf{100.00\%} & 16.67\% & 5.17 & 51.82 \\
    Doubao-Seed-2.1-Pro & 83.33\% & \textbf{50.00\%} & 5.67 & \textbf{16.29} \\
    \bottomrule
  \end{tabular}
  \end{adjustbox}
\end{table}

All four models generated locators that satisfy the code and interface requirements under all six
configurations. The final operator match rates of Qwen3.8-Flash and DeepSeek-V4.1-Flash both reach
100.00\%, while those of Kimi-K3.1-Pro and Doubao-Seed-2.1-Pro are both 83.33\%. Doubao-Seed-2.1-Pro
achieves the highest strict convergence rate and the lowest initial localization error, with values
of 50.00\% and 16.29 mm. Kimi-K3.1-Pro requires the fewest average iterations, at 3.67. Considering
both the strict convergence rate and the initial localization error, Doubao-Seed-2.1-Pro exhibits
the best locator generation capability in this experiment.

\subsection{3D Localization Accuracy Evaluation}

Section~4.3 evaluates whether locator candidates meet the validation criteria during generation.
Here, we compare the initially generated locators with those obtained through iterative validation
feedback on an independent set of frozen test scenes. Both conditions for each model use the same
600 frozen test scenes, with 100 scenes per task across six tasks. The results are shown in
Table~\ref{tab:accuracy}.

\begin{table*}[!tbp]
  \centering
  \caption{3D Localization Accuracy of One-Shot and Iterative Locators.}
  \label{tab:accuracy}
  \small
  \setlength{\tabcolsep}{4.5pt}
  \begin{adjustbox}{width=\linewidth}
  \begin{tabular}{@{}llcccccc@{}}
    \toprule
    \textbf{Model} & \textbf{Condition} & \textbf{Valid rate} & \textbf{Mean (mm)} & \textbf{Median (mm)} & \textbf{P95 (mm)} & \textbf{Within 10 mm} & \textbf{Within 20 mm} \\
    \midrule
    Kimi-K3.1-Pro & One Shot & 74.50\% & 34.98 & 23.17 & 69.03 & 19.00\% & 30.00\% \\
     & Iterative & \textbf{97.50\%} & 47.24 & 11.26 & 195.54 & 44.33\% & 56.67\% \\
    \addlinespace[1.5pt]
    Qwen3.8-Flash & One Shot & 80.33\% & 40.04 & 7.01 & 185.28 & 49.33\% & 56.83\% \\
     & Iterative & 94.17\% & 73.15 & 41.29 & 202.16 & 35.00\% & 41.33\% \\
    \addlinespace[1.5pt]
    DeepSeek-V4.1-Flash & One Shot & 80.33\% & 50.50 & \textbf{5.34} & 199.79 & 47.00\% & 47.33\% \\
     & Iterative & 77.67\% & 58.80 & 8.26 & 286.40 & 40.83\% & 48.50\% \\
    \addlinespace[1.5pt]
    Doubao-Seed-2.1-Pro & One Shot & 83.17\% & \textbf{15.58} & 5.89 & \textbf{66.60} & \textbf{50.50\%} & \textbf{68.83\%} \\
     & Iterative & 94.67\% & 66.26 & 8.85 & 194.17 & 50.17\% & 52.50\% \\
    \bottomrule
  \end{tabular}
  \end{adjustbox}
  \par\smallskip
  \noindent\begin{minipage}{\linewidth}
    \footnotesize\raggedright
    Valid rate and the proportions within 10 mm and 20 mm are computed over all test scenes.
    Mean, median, and P95 errors are computed over valid detections.
  \end{minipage}
\end{table*}

In the one-shot condition, Doubao-Seed-2.1-Pro achieved the lowest mean and P95 errors, at 15.58 mm
and 66.60 mm, respectively, and the highest proportion within 20 mm, at 68.83\%. With iterative
refinement, Kimi-K3.1-Pro's valid rate increased from 74.50\% to 97.50\%, its proportion within
10 mm rose from 19.00\% to 44.33\%, and its median error decreased from 23.17 mm to 11.26 mm.
Across all four models, the mean and P95 errors among valid detections increased after refinement.

The task-level results clarify these changes. On tube pickup in Pipette, refinement yielded 100 newly
valid detections for Kimi-K3.1-Pro, with a mean error of 158.34 mm and no detections within 20 mm.
On pipette pickup, Doubao-Seed-2.1-Pro's mean error increased by 160.75 mm across the 99 scenes
with valid outputs in both conditions, showing that accuracy also degraded on scenes that were
already localizable. These results motivate evaluating detection coverage alongside geometric
accuracy and requiring candidates to pass independent validation before downstream execution.

\FloatBarrier

\subsection{Ablation Study of LabFixer Components}

To analyze the impact of each LabFixer component on task performance, we progressively add the
Monitor, Corrector, and Completer on three tasks: Pick, Place, and Press, and compare the task
success rates under different configurations. Each task is evaluated for 100 episodes under each
configuration, and the results are shown in Table~\ref{tab:ablation}.

\begin{table}[H]
  \centering
  \caption{Task-Wise Ablation Results of LabFixer.}
  \label{tab:ablation}
  \footnotesize
  \setlength{\tabcolsep}{2.5pt}
  \begin{adjustbox}{max width=\linewidth}
  \begin{tabular}{@{}lcccc@{}}
    \toprule
    \textbf{Module} & \textbf{Pick} & \textbf{Place} & \textbf{Press} & \shortstack{\textbf{Overall}\\\textbf{Task}} \\
    \midrule
    A: VLA only & \shortstack{0/100\\(0.00\%)} & \shortstack{60/100\\(60.00\%)} & \shortstack{75/100\\(75.00\%)} & 45.00\% \\
    B: +Monitor & \shortstack{1/100\\(1.00\%)} & \shortstack{58/100\\(58.00\%)} & \shortstack{74/100\\(74.00\%)} & 44.33\% \\
    C: +Corrector & \shortstack{67/100\\(67.00\%)} & \shortstack{73/100\\(73.00\%)} & \shortstack{94/100\\(94.00\%)} & 78.00\% \\
    D: Full & \shortstack{\textbf{69/100}\\\textbf{(69.00\%)}} & \shortstack{\textbf{76/100}\\\textbf{(76.00\%)}} & \shortstack{\textbf{95/100}\\\textbf{(95.00\%)}} & \textbf{80.00\%} \\
    \bottomrule
  \end{tabular}
  \end{adjustbox}
\end{table}

With only the Monitor added, the overall success rate changes from 45.00\% to 44.33\%, indicating
that the monitoring module alone has a minor impact on the task success rate. After adding the
Corrector, the overall success rate reaches 78.00\%. Specifically, the success rate on the Pick task
increases from 1.00\% to 67.00\%, indicating that the error correction mechanism yields a
substantial improvement on this task. The complete system achieves success rates of 69.00\% on Pick,
76.00\% on Place, and 95.00\% on Press, reaching an overall rate of 80.00\%. These results indicate
that the Corrector is the primary source of the success rate improvement, and the complete system
achieves high success rates across all three tasks.

\subsection{Computational Overhead Analysis}

To evaluate the computational overhead introduced by LabFixer, we measure the computation time of
each component---the RGB-D Locator, Monitor, Corrector, and Completer---and report the mean, median,
P95, P99, and maximum values. The results are shown in Table~\ref{tab:overhead}.

\begin{table}[H]
  \centering
  \caption{Component-Level Computational Overhead of LabFixer.}
  \label{tab:overhead}
  \footnotesize
  \setlength{\tabcolsep}{2.6pt}
  \begin{adjustbox}{max width=\linewidth}
  \begin{tabular}{@{}lrrrrr@{}}
    \toprule
    \textbf{Component} & \textbf{Mean (ms)} & \shortstack{\textbf{Median}\\\textbf{(ms)}} & \textbf{P95 (ms)} & \textbf{P99 (ms)} & \shortstack{\textbf{Maximum}\\\textbf{(ms)}} \\
    \midrule
    RGB-D Locator & 4.8459 & 4.7373 & 9.6443 & 11.9302 & 100.7163 \\
    Monitor & 0.0036 & 0.0032 & 0.0049 & \textbf{0.0064} & 48.0905 \\
    Corrector & 2.3990 & 2.3447 & 2.6090 & 3.7846 & 50.9328 \\
    Completer & \textbf{0.0030} & \textbf{0.0026} & \textbf{0.0047} & 0.0075 & \textbf{0.0709} \\
    \bottomrule
  \end{tabular}
  \end{adjustbox}
\end{table}

The RGB-D Locator has the highest median computation time among the four components at 4.7373 ms,
while the Corrector has a median computation time of 2.3447 ms. The Monitor and Completer have
median computation times of 0.0032 ms and 0.0026 ms, indicating that their single-pass computational
overhead is small. Combined with the ablation results, the Corrector improves the task success rate
while maintaining its computation time on the order of milliseconds. The P95 and P99 of the RGB-D
Locator are 9.6443 ms and 11.9302 ms, both higher than its median, and the maximum value reaches
100.7163 ms, indicating a long-tailed distribution in its computation time. The maximum computation
times of the Monitor and Corrector are also significantly higher than their respective P99 values;
therefore, reporting only the average time is insufficient to capture a small number of high-latency
calls.

Overall, the typical computational overhead of each LabFixer component is on the order of
milliseconds or sub-milliseconds, while simultaneously improving success rates across multiple
tasks. This indicates that the method improves task success rates with low component computational
overhead.

\FloatBarrier

\section{Conclusion}
\label{sec:conclusion}

We propose LabFixer, a training-free, plug-and-play closed-loop execution recovery framework for
laboratory robotic manipulation. LabFixer combines the semantic understanding of Vision-Language
Models (VLMs) with verifiable RGB-D locators, determines the error correction target based on the
relative relationship between visual landmarks and the manipulation point, and corrects critical
action deviations through three modules: monitoring, recovery, and completion verification.
Experiments on two scientific laboratory simulation platforms demonstrate that the framework
improves the task success rates of multiple policies without fine-tuning the base policy. LabFixer
presents an effective approach to improving the reliability of laboratory robotic manipulation by
integrating target localization with execution recovery.

\bibliography{LabFixer}
\bibliographystyle{icml2027}

\end{document}